\documentclass[letterpaper]{article} 
\IfFileExists{aaai2027.sty}{\usepackage{aaai2027}}{\usepackage{aaai2026}} 
\usepackage{times}  
\usepackage{helvet}  
\usepackage{courier}  
\usepackage[hyphens]{url}  
\usepackage{graphicx} 
\usepackage{natbib}  
\usepackage{caption} 
\usepackage{amsmath}
\usepackage{amssymb}
\usepackage{booktabs}
\usepackage{multirow}
\usepackage{tikz}
\usetikzlibrary{positioning,arrows.meta,fit,calc}

\nocopyright

\newcommand{\vjepa}{V-JEPA~2.1}
\newcommand{\Aa}{A1(a)}
\newcommand{\Ab}{A1(b)}
\newcommand{\Ac}{A1(c)}
\newcommand{\At}{A2}
\newcommand{\dba}{\Delta_{b-a}}
\newcommand{\dbc}{\Delta_{b-c}}

\title{Rollout or Routine? A Frozen V-JEPA Predictor versus Workflow Priors \\ for Surgical Step Anticipation}

\author{
Luis Gerardo Rodriguez Garcia\textsuperscript{\rm 1}\equalcontrib,
Sebastian Morelli Moreno\textsuperscript{\rm 1}\equalcontrib,
Marien Escobar Gomez\textsuperscript{\rm 1}\equalcontrib,
Justyna Krzywdziak\textsuperscript{\rm 1,2}\corresponding,
Anna-Mariia Vitkovska\textsuperscript{\rm 1},
Kamil Kwarciak\textsuperscript{\rm 1,2},
Daria Hemmerling\textsuperscript{\rm 1,2}
}
\affiliations{
    \textsuperscript{\rm 1}SoftServe Inc.,
    \textsuperscript{\rm 2} AGH University of Krakow, Poland.\\
    jkrzywdziak@agh.edu.pl
}

\begin{document}

\maketitle


\begin{abstract}
Latent world models such as V-JEPA pair a video encoder with a predictor trained to fill in masked regions in representation space. We ask whether the frozen predictor of a general-purpose video model carries information about how a surgical procedure will unfold, beyond the encoder and beyond the procedure's own script. On GraSP (13 robot-assisted radical prostatectomies, 21 steps), we anticipate the step under way 30\,s, 2, 5 and 10\,min ahead. Attentive probes with one shared recipe read four frozen feature sets: V-JEPA~2.1 encoder tokens, encoder plus predicted future tokens, a token-matched control with predictor outputs at observed positions, and InternVideo2. They are compared with label-only workflow priors that use the recognized or the ground-truth current step, under a decision rule fixed before probe training (exact paired sign-flip tests over procedures). On fold~1\,$\leftrightarrow$\,fold~2, future predictor tokens change macro-F1 by less than one point at every horizon, as does the token-matched control. The primary comparison is inconclusive. No frozen video arm beats the best label-only prior that knows the current step, which leads by at least 26 and 12 points at 30\,s and 2\,min. From 5\,min the comparison is inconclusive. Post hoc, given the ground-truth current step and its timing, video features add about 7 points at 5 and 10\,min and then beat the prior.
\end{abstract}


\section{Introduction}
\label{sec:intro}
A medical world model should do more than describe the present state of a patient or a procedure. It should also predict how that state will evolve over time. In the operating room, the most direct test of such a model is anticipation: knowing which surgical step will be under way in a few minutes allows a system to prepare instruments, alert staff and update the schedule \citep{maierhein2017sds,rivoir2020rethinking,yuan2021anticipation}. Recognition of the current phase or step from video is already well established in the literature \citep{twinanda2017endonet,czempiel2020tecno,gao2021transsvnet}. Anticipation is a much harder and less studied task, especially at horizons of a few minutes \citep{boels2025swag,sharma2025surgfutr}.

Joint-embedding predictive architectures (JEPAs) offer a cheap route to a latent world model \citep{lecun2022path,assran2023ijepa,bardes2024vjepa}. V-JEPA~2 and \vjepa{} ship a video encoder together with the predictor used in pretraining. The predictor maps the visible tokens of a clip to representations of masked spatio-temporal positions \citep{assran2025vjepa2,murlabadia2026vjepa21}. For action anticipation on EPIC-KITCHENS-100 \citep{damen2022epic100}, the V-JEPA protocol encodes the observed context, queries the predictor at the 1\,s-ahead spatio-temporal positions, and concatenates the predicted tokens with the encoder tokens before a trainable attentive probe on the frozen backbone \citep{assran2025vjepa2}.
If the predictor has learned how scenes evolve, these predicted latents should carry information about the future that the encoder alone lacks. Recent evidence on human video points the other way. On early action recognition, the rollout of a shipped JEPA predictor ``adds essentially nothing'' over the encoder, and the base model's own predictor head even lowers accuracy \citep{wei2026humanjepa}.

Surgery is a sharp test of this question for two reasons. First, procedures follow a script. At long horizons, the next step may be largely determined by the current step and how long it has lasted. On Cholec80 \citep{twinanda2017endonet}, a baseline that samples future phases from class frequencies conditioned on the current phase is competitive with learned anticipation models ``due to the strong priors inherent in structured workflows'' \citep{boels2025swag}. Any claim that a video model anticipates must therefore beat a well-built workflow prior, not only a weak one. Second, the predictor's native reach is short. Its targets are positions inside the clip's own token grid, a few seconds ahead, while clinically useful horizons are minutes. A gain from adding predictor tokens could thus come from short-range dynamics that are informative about long-range structure, or simply from giving the probe more tokens.


We test whether the frozen \vjepa{} predictor carries future information that the encoder lacks on surgical video, and whether either beats a workflow prior as the horizon grows from 30\,s to 10\,min. The setting is GraSP \citep{ayobi2024grasp}: 13 robot-assisted radical
prostatectomies (RARP) and 21 annotated steps, evaluated at 30\,s, 2, 5 and 10\,min. 

\textbf{Our contributions are}:
\begin{itemize}
    \item A matched protocol that isolates the predictor. We compare three readouts of the same clip: the encoder alone, the encoder plus predicted future tokens, and a control that queries the predictor at positions already observed. All three use the same encoder pass, input window, pooling rule and probe architecture, the future- and observed-position readouts have matching token counts, and the encoder-only readout is the baseline. InternVideo2 \citep{wang2024internvideo2} is an external reference.
    \item Leakage-controlled priors a fold-wise workflow prior on current step and its timing (recognized and oracle step) and the horizon-conditional entropy of the future GraSP step.
    \item A decision rule over four outcomes (helps, equivalent, hurts, inconclusive), fixed in code before any probe, using exact paired sign-flip tests over procedures.
    \item Adding the predictor's future tokens changes macro-F1 by less than one point at every horizon on fold~1\,$\leftrightarrow$\,fold~2, the same as a token-matched control, and the primary comparison with the encoder is inconclusive. No frozen video arm beats a label-only prior that knows the current step. Given that step and its timing (post hoc), video features add about 7 macro-F1 points at 5 and 10\,min and beat the prior, which suggests that frozen video carries information at minute horizons beyond the current step.
\end{itemize}

\begin{figure*}[th!]
\centering
\includegraphics[width=0.8\textwidth]{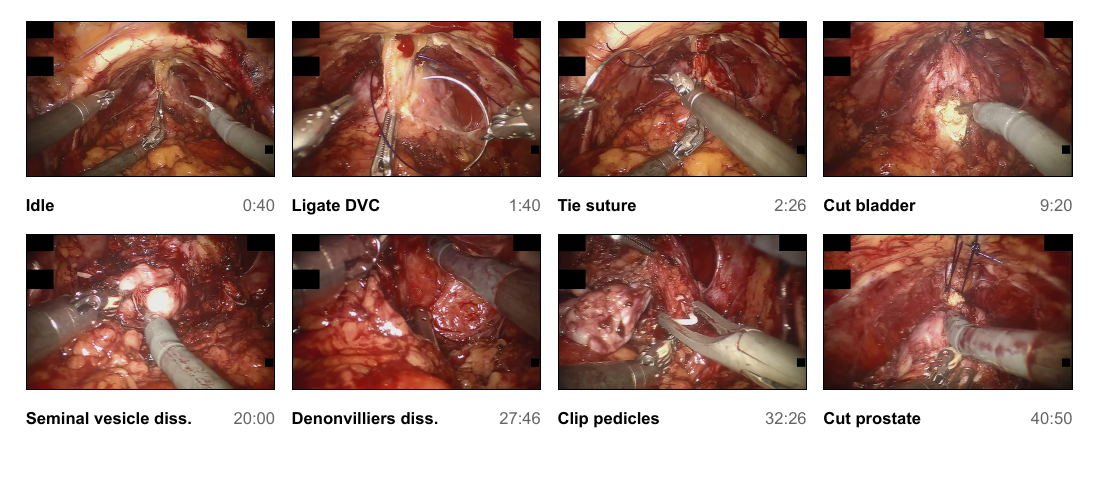}
\caption{Eight official 1\,fps keyframes of test procedure CASE051, in temporal order, with the ground-truth step and the time from the start of the video.}
\label{fig:grasp-samples}
\end{figure*}


\section{Related Work}

World models learn to predict the consequences of the passage of time or of
actions, in pixel space or in a learned latent space
\citep{ha2018world,hafner2025dreamerv3}. JEPAs predict in representation space
only: a predictor maps the embeddings of visible context to the embeddings of
masked targets, so unpredictable pixel detail is never reconstructed
\citep{lecun2022path,assran2023ijepa}. V-JEPA extends this to video
\citep{bardes2024vjepa}, and V-JEPA~2 reuses its pretrained predictor for action
anticipation and, after action-conditioned post-training, for robot planning
\citep{assran2025vjepa2}. V-JEPA~2.1 adds a dense predictive loss and deep
self-supervision, and reports strong frozen-probe results on EPIC-KITCHENS-100
and Ego4D anticipation \citep{murlabadia2026vjepa21}. How far such a predictor
can see is less clear. Its targets lie inside a short clip, and ThinkJEPA argues
that short observation windows bias predictors toward local extrapolation and
make long-horizon semantics hard to capture, it adds a vision-language model to
supply longer-range guidance \citep{zhang2026thinkjepa}. Our horizons, 30\,s to
10\,min, lie well beyond the predictor's token grid.

Action anticipation names an action before it starts. On EPIC-KITCHENS-100, the
model observes a segment that ends 1\,s before the action begins
\citep{damen2022epic100}. Task-specific forecasters unroll recurrent or causal transformer models into the future \citep{furnari2021rulstm,girdhar2021avt}. The V-JEPA protocol reuses the frozen pretrained predictor instead of training a task-specific forecaster: it queries the predictor at the positions 1 s ahead and passes the predicted tokens, together with the encoder tokens, to
an attentive probe \citep{assran2025vjepa2}. JFAA uses this recipe with
V-JEPA~2.1 and ranked first in the 2026 EPIC-KITCHENS-100 anticipation
challenge, without an encoder-only comparison \citep{chu2026jfaa}. Whether the
predictor, rather than the encoder, is the source of such gains is rarely
isolated. Human-JEPA isolates it for early action recognition in human video:
the predictor head shipped with V-JEPA~2.1 lowers accuracy, while its own
adapted head leaves it intact \citep{wei2026humanjepa}. We examine the
predictor's contribution to surgical step anticipation and include a
token-matched control.

Medical world models simulate how a patient state evolves, from tumor progression \citep{yang2025mewm} to ICU trajectories rolled forward by a JEPA predictor \citep{yang2026clinjepa}. Surgical world models generate or evaluate video for simulation and robot learning \citep{li2024endora,koju2025surgwm,he2025surgworld,zbinden2025cosmossurg}, and benchmarks score their rollouts \citep{pan2026surgvista,liu2026surgwmbench,chen2025surgveo}. These works evaluate video generation, instrument-motion prediction, or robot policy learning and evaluation, rather than minute-scale surgical step anticipation. SurgWorld is closest to our question: its predictor estimates the representation of a target clip shifted forward by up to 32\,s, and a probe on it outperforms a matched V-JEPA~2 baseline \citep{yue2026surgworld}. We instead test whether near-future features from a frozen, general-domain predictor improve step anticipation 30\,s to 10\,min ahead.

Phase and step recognition is a well-studied task, from EndoNet on Cholec80
\citep{twinanda2017endonet} to temporal convolutional and transformer models
\citep{czempiel2020tecno,gao2021transsvnet}. Anticipation work has predicted
instrument usage and phase onsets within a few minutes
\citep{rivoir2020rethinking,yuan2021anticipation}, remaining surgery duration
\citep{twinanda2019rsdnet}, and future phase sequences over tens of minutes
\citep{boels2024supra,boels2025swag}. SWAG's Naive1 baseline carries the
current phase forward, Naive2 samples future phases from a distribution
conditioned on the recognized current phase and on the horizon, and was
competitive with learned anticipation models on Cholec80 \citep{boels2025swag}.
SPARTAN pairs real-time phase anticipation with phase and action-triplet
recognition on a robotic training task \citep{cunico2026spartan}. SurgFUTR casts future
prediction as classifying state transitions, and its benchmark includes the time
to the next step transition on GraSP within 2, 3 and 5\,min
\citep{sharma2025surgfutr}. \citet{on2026mca} separate the two sources of
information directly: in aneurysm clipping, a model that reads the step labels
of the past minute predicts the steps of the next minute better than a
video-only model, and combining both does best. These methods train
task-specific temporal models. We instead keep the backbone frozen and isolate what its pretrained predictor contributes. We also extend the workflow
prior with the time elapsed in the current step, and evaluate it with both the
recognized and the ground-truth current step.

Self-supervised pretraining on surgical video has produced EndoFM \citep{wang2023endofm}, EndoViT \citep{batic2024endovit} and latent-prediction encoders such as SurgMotion \citep{wu2026surgmotion} and EndoWorld-JEPA \citep{wang2026endoworld}, general-domain V-JEPA encoders have also been applied to surgery directly \citep{pezold2025generic}. OmniRAS continues V-JEPA~2.1 pretraining on about 2,650\,h of surgical video, GraSP included \citep{borgioli2026omniras}. These encoders are evaluated on recognition and dense perception. We use only the public, general-domain V-JEPA~2.1 and InternVideo2 checkpoints \citep{murlabadia2026vjepa21,wang2024internvideo2}.

\section{Data and Task}
\label{sec:data}

\subsection{Source and labels}
We use GraSP \citep{ayobi2024grasp}: 13 robot-assisted radical prostatectomies (RARP) recorded with a da~Vinci Si system at the Fundaci\'on Santa Fe de Bogot\'a and performed by three surgeons. The videos last 32.37\,h in total, 2.49\,$\pm$\,0.77\,h per procedure (range 0.69-3.86\,h), and are released as 30\,fps frames. The data are anonymized, collected with patient consent and ethics approval, and public under the MIT license. We use the long-term labels (final release, December 2024): every second carries one of 11 phases and one of 21 steps, and a sequence of steps forms a phase. Both include an \emph{Idle} class for pauses (e.g.\ instrument changes), the most frequent class. Two urology residents annotated independently and reached consensus, before consensus they disagreed on 37\% of seconds for steps (21\% for phases), so step boundaries are inherently uncertain, and consecutive steps can look alike (Figure~\ref{fig:grasp-samples}).
\subsection{Time base and splits}
In seven training videos (CASE001, 002, 003, 004, 007, 014, 015), the frame indices in the annotation files advance by 45 per labelled second, whereas the released frames are at 30\,fps. In the other six videos, both advance by 30. Quantities written in annotation frames would thus span 1.5$\times$ more time in test than in most training videos, so we define clip, stride and horizon in seconds (frame reading: Section~\ref{sec:backbones}).

GraSP ships two training folds of four procedures and a test set of five (Table~\ref{tab:splits}). Verdicts are read on fold~1\,$\leftrightarrow$\,fold~2: every probe and prior is fitted on one training fold and scored on the other, in both directions. The official split (fit on the 8 training videos, score the 5 test videos) is reported descriptively (Section~\ref{sec:protocol}). No validation set is improvised, no choice is made on test videos, and both designs were frozen in one \texttt{folds.json} file before any model was trained.

\begin{table}[t]
\centering
\small
\setlength{\tabcolsep}{4pt}
\begin{tabular}{@{}llcc@{}}
\toprule
Split & Videos (CASE) & Hours & Transitions \\
\midrule
Train fold 1 & 001, 004, 014, 015 & 10.67 & 991 \\
Train fold 2 & 002, 003, 007, 021 & 9.78 & 840 \\
Test         & 041, 047, 050, 051, 053 & 11.92 & 887 \\
\bottomrule
\end{tabular}
\caption{GraSP splits used in this work. The training folds and the test set follow the official release. Transitions are changes of the step label at 1\,Hz, Idle included.}
\label{tab:splits}
\end{table}

\subsection{Anticipation targets}
Let $s_v(t)$ be the step label of video $v$ at second $t$, and let $\tau_v(t)$ be the time elapsed since the current step began. For a horizon $h \in \mathcal{H} = \{30\,\text{s}, 2, 5, 10\,\text{min}\}$, the primary target is the \emph{step at} $t+h$,
\begin{equation}
    y_h(v,t) = s_v(t+h),
\end{equation}
a 21-way classification. Video arms and priors are trained and scored on this same target. A secondary binary target asks whether the step changes within the horizon, $c_h(v,t) = \mathbf{1}\big[\exists\, u \in (t, t+h] : s_v(u) \neq s_v(t)\big]$. Anchors $t$ are taken every 2\,s, which gives 58{,}262 anchors over the 13 videos. Anchors whose $t+h$ falls past the video end have no target: 6.7\% of all anchors at $h=10$\,min, but 24\% of CASE051, the shortest test video (42\,min). All arms and priors are scored on the same anchors per horizon. The entropy table uses a \emph{common anchor set}, the anchors valid at 10\,min, so that it does not mix horizon effects with end-of-video effects.
A prior conditioned on ``current step $=$ Idle'' carries little information about the next surgical step and would hand video arms easy points. The primary evaluation is therefore the \emph{surgical stratum}, in which both $s_v(t)$ and $y_h(v,t)$ are non-Idle. Because this stratum is selected with the target label, all anchors are reported as a secondary result (Appendix~\ref{sec:appendix}). Idle is kept as a class in training.

\section{Feature Arms, Probe and Baselines}
\label{sec:method}

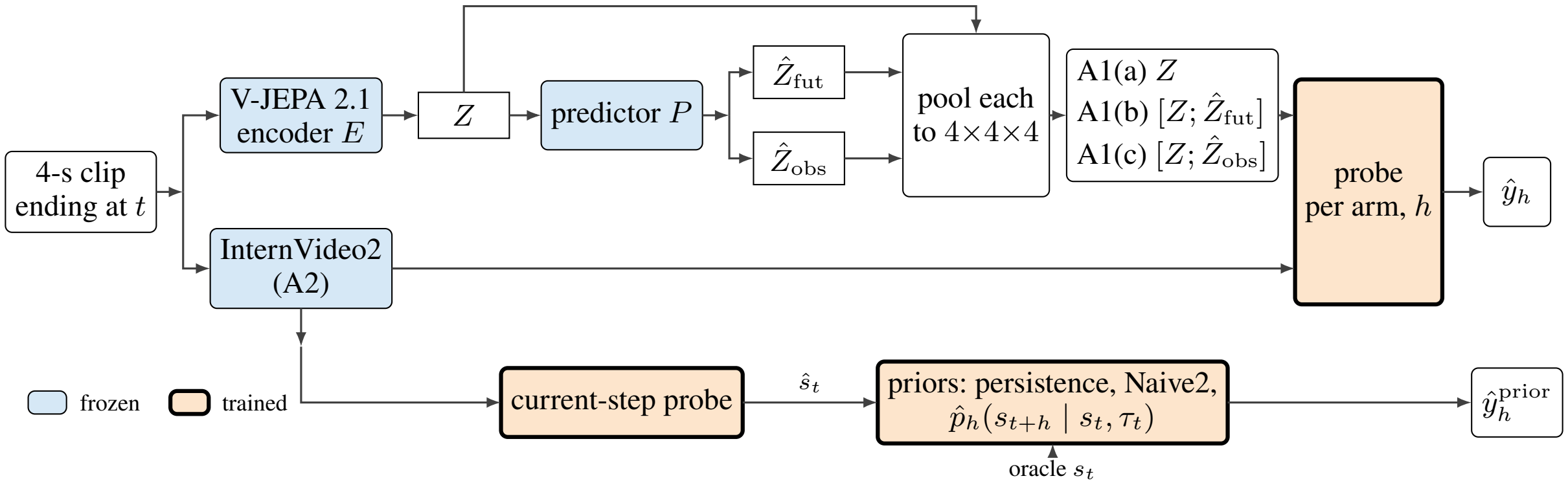
\begin{figure*}[t]
\centering
\resizebox{0.9\textwidth}{!}{
\begin{tikzpicture}[
    font=\footnotesize,
    every node/.style={outer sep=0pt, inner sep=3pt, align=center},
    box/.style={draw, rounded corners=2pt, fill=white, minimum height=0.72cm},
    frozen/.style={box, fill={rgb,255:red,214;green,232;blue,246}},
    trained/.style={box, line width=1.2pt, fill={rgb,255:red,253;green,229;blue,204}},
    tok/.style={draw, fill=white, minimum height=0.48cm, minimum width=0.95cm},
    arr/.style={-{Latex[length=1.5mm]}, semithick, draw=black!75},
    lab/.style={font=\scriptsize, inner sep=1pt, align=center},
]
\node[box] (clip) at (1.05,2.05) {4-s clip\\ending at $t$};
\node[frozen] (enc) at (3.35,2.85) {\vjepa{}\\encoder $E$};
\node[frozen] (iv2) at (3.35,1.25) {InternVideo2\\(\At{})};
\node[tok] (Z) at (5.05,2.85) {$Z$};
\node[frozen, minimum width=1.45cm] (pred) at (6.70,2.85) {predictor $P$};
\node[tok] (Zf) at (8.55,3.30) {$\hat Z_{\mathrm{fut}}$};
\node[tok] (Zo) at (8.55,2.40) {$\hat Z_{\mathrm{obs}}$};
\node[box, minimum height=1.70cm, minimum width=1.35cm] (pool) at (10.40,2.85) {pool each\\to $4{\times}4{\times}4$};
\node[box, align=left, minimum height=1.15cm, minimum width=1.85cm] (arms) at (12.45,2.85) {%
  \Aa{} $Z$\\[1pt]
  \Ab{} $[Z;\hat Z_{\mathrm{fut}}]$\\[1pt]
  \Ac{} $[Z;\hat Z_{\mathrm{obs}}]$};
\node[trained, minimum height=2.35cm, minimum width=1.25cm] (probe) at (14.50,2.05) {probe\\per arm, $h$};
\node[box, minimum width=0.70cm] (yhat) at (16.05,2.05) {$\hat y_h$};

\node[trained, minimum width=2.35cm] (cur) at (6.70,-0.15) {current-step probe};
\node[trained, minimum width=3.55cm] (prior) at (11.20,-0.15) {priors: persistence, Naive2,\\$\hat p_h(s_{t+h}\mid s_t,\tau_t)$};
\node[box, minimum width=0.95cm] (yprior) at (16.05,-0.15) {$\hat y_h^{\mathrm{prior}}$};
\node[lab] (oracle) at (11.20,-0.85) {oracle $s_t$};

\node[frozen, minimum width=0.40cm, minimum height=0.24cm] (lf) at (0.70,-0.15) {};
\node[lab, right=3pt of lf] (lft) {frozen};
\node[trained, minimum width=0.40cm, minimum height=0.24cm, right=8pt of lft] (lt) {};
\node[lab, right=3pt of lt] {trained};

\draw[arr] (clip.east) -- ++(0.28,0) coordinate (cj);
\draw[arr] (cj) |- (enc.west);
\draw[arr] (cj) |- (iv2.west);
\draw[arr] (enc) -- (Z);
\draw[arr] (Z) -- (pred);
\draw[arr] (pred.east) -- ++(0.28,0) coordinate (pj);
\draw[arr] (pj) |- (Zf.west);
\draw[arr] (pj) |- (Zo.west);
\draw[arr] (Z.north) -- ++(0,0.90) -| (pool.north);
\draw[arr] (Zf.east) -- (pool.west |- Zf.east);
\draw[arr] (Zo.east) -- (pool.west |- Zo.east);
\draw[arr] (pool) -- (arms);
\draw[arr] (arms.east) -- (probe.west |- arms.east);
\draw[arr] (iv2.east) -- (probe.west |- iv2.east);
\draw[arr] (probe.east) -- (yhat.west);
\draw[arr] (iv2.south) -- ++(0,-0.40) coordinate (id);
\draw[arr] (id) |- (cur.west);
\draw[arr] (cur) -- node[lab, above=2pt] {$\hat s_t$} (prior);
\draw[arr] (prior) -- (yprior);
\draw[arr] (oracle) -- (prior);
\end{tikzpicture}}
\caption{Protocol. Blue boxes are frozen, orange boxes are trained or fitted. A 4-s clip ending at $t$ (16 frames at 4\,fps) is encoded once. Frozen $P$ is queried twice on that encoding, once for the future window $(t{+}1\,\text{s},\,t{+}5\,\text{s}]$ and once for the 8 observed slots, and each token set is then pooled to $4{\times}4{\times}4$. \Aa{}-\Ac{} differ only in which pooled sets reach the probe, \At{} is InternVideo2 on 4 of the same frames. One probe is trained per arm and horizon $h$. Priors use only labels (current step and its timing). $P$ is not rolled out to $t{+}h$.}
\label{fig:protocol}
\end{figure*}

\subsection{Clips and backbones}
\label{sec:backbones}
\subsubsection{Clip}

Every arm reads the same clip (Figure~\ref{fig:protocol}). For an anchor $t$ it consists of 16 time points at 4\,fps that cover the window $(t-4\,\text{s},\, t]$, at offsets $3.75, 3.5, \dots, 0$\,s before $t$. No frame after $t$ enters any arm. The offsets are converted to annotation frame indices per video (Section~\ref{sec:data}). In the seven videos whose indices advance by 45 per second, only two of every three indices have a released frame, so each time point snaps to the nearest available frame at or before it (at most 22\,ms), anchors never move. Each backbone takes its native number of frames from these 16 points: \vjepa{} uses all 16, and InternVideo2 uses every fifth point (offsets 3.75, 2.5, 1.25 and 0\,s). Frames are never repeated to fill a longer input.

\subsubsection{\vjepa{}}
We use the public ViT-L/16 checkpoint at 384\,px (\texttt{vjepa2\_1\_vitl\_dist\_vitG\_384}), which ships the encoder together with its pretraining predictor \citep{murlabadia2026vjepa21}. Both are loaded from the official repository and kept frozen. Frames are preprocessed with the official evaluation transform (short side 438\,px, $384\times384$ center crop, ImageNet normalization). With a tubelet of 2 frames and $16\times16$ patches, the encoder maps the 16 frames to $Z \in \mathbb{R}^{8 \times 24 \times 24 \times 1024}$, that is, $T_c = 8$ time slots of $24\times24$ tokens (4{,}608 tokens). The encoder output stacks features from several depths. As in the official anticipation code, the probe reads the last-layer features, and the predictor receives the full output. Inference runs under bf16 autocast without gradients. As a robustness check, we also extract V-JEPA~2 ViT-L at 256\,px \citep{assran2025vjepa2} with the same pipeline for all 13 videos (Section~\ref{sec:results}).

\subsubsection{Querying the predictor}
The predictor fills in masked positions of a fixed token grid. It was pretrained on 64-frame clips, so its grid has 32 time slots. We place the 8 observed slots at the start of the grid. At our 4-fps sampling a slot spans 0.5\,s, so the grid ends 12\,s after $t$. Horizons of 30\,s to 10\,min do not correspond to any position in the grid, and extrapolating its positional encodings to them would be undefined. We therefore query the predictor as the V-JEPA action-anticipation evaluation does \citep{assran2025vjepa2}. The predictor sees all observed tokens as context, and the targets for an anticipation time $\delta_0$ start at slot
\begin{equation}
    k_0 = T_c + \left\lfloor \delta_0 f / r \right\rfloor ,
\end{equation}
with $f = 4$\,fps and tubelet $r = 2$. We use $\delta_0 = 1$\,s, the value used on EPIC-KITCHENS-100 \citep{damen2022epic100}, which gives $k_0 = 10$. Unlike the official single slot, we predict slots 10 to 17, covering $(t+1\,\text{s},\, t+5\,\text{s}]$ with the same size and pooling as the encoder part. The same predicted tokens serve as features for \emph{every} horizon $h$. Our claim is therefore about \emph{short-range predicted latents used as features for long-horizon anticipation}, not about rolling the model out to $t+h$.

\subsubsection{Feature arms}
Let $\hat Z_{\text{fut}} = P(Z;\, \text{slots } 10\text{-}17)$ be the predictor output for the future window, and $\hat Z_{\text{obs}} = P(Z;\, \text{slots } 0\text{-}7)$ the output of a second call that places the mask tokens at the 8 observed slots, with the same context. Both calls use the same encoder pass. The arms are
\begin{align}
    \text{\Aa{}:}\;& Z, \\
    \text{\Ab{}:}\;& [\,Z \,;\, \hat Z_{\text{fut}}\,], \\
    \text{\Ac{}:}\;& [\,Z \,;\, \hat Z_{\text{obs}}\,],
\end{align}
where $[\cdot\,;\cdot]$ concatenates along the token dimension and predicted tokens are concatenated without rescaling, as in the official code.
\Ac{} has the same token count as \Ab{} and passes through the same predictor, but it contains no position after $t$. Since these positions are also in the context, $\hat Z_{\text{obs}}$ is a re-encoding of observed content. \Ac{} therefore controls token count and predictor computation, not masked prediction. Hence $\dba$ measures what the predictor output adds to the encoder, and $\dbc$ separates future content from extra tokens or extra predictor computation. The probe has no positional or type embedding, so it can tell predicted tokens from encoder tokens only by their content.

\subsubsection{InternVideo2 (\At{})}
As a reference backbone with strong video-recognition performance and no latent predictor, we use InternVideo2-1B stage~2 with 4 frames at 224\,px \citep{wang2024internvideo2}. The 4 frames are taken from the same clip (see above). The attentive probe reads the encoder's 1{,}408-d patch tokens, pooled as below, the linear readout uses the 768-d projected vector. \At{} also provides the \emph{recognized current step} for the realistic prior (Section~\ref{sec:baselines}).

\subsection{Token pooling and caching}
Full token grids do not fit on our storage. At a 2-s stride (58{,}262 clips), the encoder tokens of \Aa{} alone would need about 550\,GB in fp16. We therefore apply one pooling rule to every token set of every arm: each token set is averaged over pairs of time slots and over a $4\times4$ grid of spatial blocks, which gives 4 time bins $\times$ 16 positions $=$ 64 tokens. For \vjepa{} at 384\,px each pooled token is the mean of $2\times6\times6 = 72$ tokens. \Aa{} thus has 64 tokens per clip, and \Ab{} and \Ac{} have 128 (64 encoder and 64 predictor tokens). \At{} has 64 tokens of 1{,}408 dimensions (4 frames $\times$ $4\times4$), its class token is not used.
For the linear readout of the \vjepa{} arms we also store the mean of each token set, concatenated. Pooling is a deviation from the official probe, which reads full token grids. We apply it identically to every arm, but we did not measure its cost relative to native tokens.

\subsection{Attentive probe}
Every arm is read out by the same attentive probe, re-implemented from the V-JEPA anticipation evaluation \citep{assran2025vjepa2}. It has 4 blocks: 3 self-attention blocks over the cached tokens, followed by one cross-attention block in which 3 learned query tokens attend to them (16 heads, MLP ratio 4). Each query feeds its own linear head: the step at $t+h$ (21 classes, the target), whether the step changes within $h$ (2 classes, the secondary task), and the current step (21 classes, an auxiliary target). The loss is the unweighted sum of the three cross-entropies over the anchors that have a target. In the surgical stratum the Idle logit of the step-at-$t+h$ head is masked, since that target is never Idle.

The official evaluation selects the learning rate among several candidates on its evaluation split. With eight training procedures we have no data to spare for such a search, so every setting was fixed before any run: AdamW with learning rate $3\cdot10^{-4}$ and weight decay $10^{-4}$ (not applied to biases and 1-D parameters), batch size 64, 20 epochs, cosine decay to zero without warm-up, truncated-normal initialization ($\sigma = 0.02$) and bf16 autocast. The settings are identical for every arm, horizon, stratum and split. One probe is trained per arm, horizon, stratum and split with seed 1. For \Aa{} and \Ab{} we repeat this with seeds 2 and 3 in both designs (descriptive), which change both the initialization and the batch order. As a secondary readout, linear classifiers with the same three heads are trained on the pooled vector with the same optimizer and schedule. A run enters the results only if its manifest (hashes of code, labels, folds and caches) passes validation.

\subsubsection{Probe with a step-and-time token (post hoc)}
After the primary results were read, we added one exploratory experiment that asks whether video adds information beyond what the bar uses. The same probe, settings and seed receive one extra input token, the \emph{step-and-time token}, that carries the ground-truth current step (one-hot), the logarithm of the time elapsed in it and the logarithm of the time since the start of the procedure, standardized on the fitting rows. We train it with the \Aa{} tokens, with the \At{} tokens, and with the extra token alone, on fold~1\,$\leftrightarrow$\,fold~2 in the surgical stratum. The probe with this token alone is a learned counterpart of the label-only priors, and the difference between a video probe with the token and the token-only probe is what video adds once the current step is known.

\subsection{Baselines}
\label{sec:baselines}
All baselines are label-only: they see only step labels and times derived from them, never the video. For each horizon, the \emph{bar} that the video arms are compared with is the label-only prior with the highest macro-F1 on fold~1\,$\leftrightarrow$\,fold~2, given the ground-truth current step. The candidates are the majority class, persistence, Naive2 and four workflow tables that condition on the current step together with its elapsed time, the previous step, the time since the start of the procedure, or both times. The bar is persistence at 30\,s and 2\,min, the workflow prior on step and elapsed time at 5\,min, and the full workflow table at 10\,min. Because it is selected on the same folds that are scored, this choice favours the bar.

\subsubsection{Persistence}
The current step continues: $\hat y_h(t) = s(t)$.

\subsubsection{Naive2}
Following SWAG \citep{boels2025swag}, Naive2 (the step-transition prior) predicts the future step from the training distribution of $s(t+h)$ given the current step, $\hat p_h(j \mid i)$, and outputs its mode rather than a sample, so that every prior is deterministic.

\subsubsection{Workflow prior}
The prior also conditions on the time elapsed in the current step. Let $b(\tau)$ map elapsed time to one of $B$ bins. From the training procedures of each fold we estimate
\begin{equation}
    \hat p_h(j \mid i, b) = \frac{n_h(i,b,j) + \alpha}{n_h(i,b) + \alpha\,|\mathcal{S}|},
\end{equation}
where $n_h(i,b,j)$ counts training anchors with current step $i$, elapsed-time bin $b$ and step $j$ at $t+h$, and $|\mathcal{S}| = 21$. The bins are the quintiles of the elapsed time of each step on the fitting rows ($B = 5$), and $\alpha = 1$. With only 8 training procedures some cells $(i, b)$ are never observed, for those we back off to $\hat p_h(j\mid i)$ and then to the marginal distribution of the target. The prior predicts $\arg\max_j \hat p_h(j\mid i,b)$. We evaluate it in two settings. In the \emph{realistic} setting, $i = \hat s(t)$ comes from a 21-class current-step probe on \At{} features, trained on training videos only, and the elapsed time is measured from the last change of the predicted step, using predictions at or before $t$, so no ground-truth label is used at test time. In the \emph{oracle} setting, $i = s(t)$ is the ground-truth step. The oracle prior uses privileged information, the ground-truth current step, so it is a benchmark, not an upper bound. The full table conditions on the current step, its elapsed-time bin and the binned time since the start of the procedure, with the same smoothing and back-off. For the binary task, the hazard prior estimates $P(c_h = 1 \mid s_t, b(\tau_t))$ in the same way.

\subsubsection{Horizon-conditional entropy}
To quantify how much uncertainty the workflow leaves for video to resolve, we estimate $H_h = H\big(S_{t+h} \mid S_t, b(\tau_t)\big)$ and $H\big(S_{t+h}\mid S_t\big)$ from all 13 procedures pooled (plug-in estimate with the same smoothing, a descriptive label statistic that includes the test labels), and compare them with the marginal entropy $H(S_{t+h})$. A small $H_h$ means that the script nearly determines the future step, which leaves little room for any video model to improve on the prior.

\section{Evaluation Protocol}
\label{sec:protocol}
The decision rule below was fixed in code before any probe was trained, and the primary comparisons were stated before any result was read.

\subsection{Metrics and design}
For the 21-way step at $t+h$, the primary metric is macro-F1 and the secondary metric is top-1 accuracy. Macro-F1 is computed per procedure over the classes present in that procedure's ground truth, from a label set frozen on the full evaluation set before scoring, and then averaged over procedures without weights, so that long videos do not dominate. A procedure that lacks some steps is not penalized for them. For the binary ``step changes within $h$'' task we report AUPRC. All arms and priors are scored on identical anchors.
Verdicts use fold~1\,$\leftrightarrow$\,fold~2: a probe fitted on one training fold is scored on the other, in both directions (8 procedures). Procedures scored by one fitted model are not independent, so these tests are exploratory. The official split (8 training, 5 test procedures) is descriptive: with 5 procedures the smallest attainable $p$ is 0.0625.

\subsection{Statistics}
For arms $X$ and $Y$ and horizon $h$, let $d_v = \text{F1}_h^{(v)}(X) - \text{F1}_h^{(v)}(Y)$ be the paired difference on procedure $v$, in macro-F1 points. We test $H_0\!: \mathbb{E}[d] = 0$ with the exact two-sided sign-flip test on the mean difference, enumerating all $2^n$ sign vectors, and report the mean difference with the interval obtained by inverting the same test at $\alpha = 0.05$. We use this test instead of a procedure-level bootstrap, which can be anti-conservative with so few procedures. With $n = 8$ the smallest attainable $p$ is $2/2^8 \approx 0.008$, so a verdict needs the differences to agree in sign on almost every procedure.

\subsection{Decision rule}
For each tested contrast, with equivalence margin $m = 2$ macro-F1 points:
\begin{itemize}
    \item \textbf{A (helps):} $p \le \alpha$ and the mean difference is positive.
    \item \textbf{D (hurts):} $p \le \alpha$ and the mean difference is negative.
    \item \textbf{B (equivalent):} the interval is bounded and lies inside $[-m, m]$.
    \item \textbf{Inconclusive:} otherwise.
\end{itemize}
A rejection (A or D) takes precedence over equivalence (B). Holm adjusts the $p$-values within the four horizons of one comparison, with the 2-min comparison tested alone and the other three in one family, the intervals are pointwise.
The primary comparison for \At{} is its difference from the bar (Section~\ref{sec:baselines}) at $h = 2$\,min in the surgical stratum, with the same difference at 30\,s, 5 and 10\,min as secondaries in one Holm family. The primary comparison for \vjepa{} is $\dba$ at $h = 2$\,min in the surgical stratum on fold~1\,$\leftrightarrow$\,fold~2, with $\dba$ at 30\,s, 5 and 10\,min in one Holm family. $\dbc$ and each \vjepa{} arm against the bar are secondary and read with the same rule. The comparisons of the post-hoc probe with the step-and-time token (Section~\ref{sec:method}) use the same rule but are reported as exploratory. Outcome~C, \emph{no video arm was shown to beat the bar}, holds if no such difference reaches $p \le \alpha$ after Holm correction. It is a failure to demonstrate superiority, not evidence that the arms are worse than the prior or equal to it. Seed variation is measured for \Aa{} and \Ab{} with three probe seeds in both designs and reported descriptively. All other cells use one seed.

\subsection{Implementation}
Splits are by procedure, and no frame of an evaluated procedure is seen in fitting. Inputs never contain future frames, labels or embeddings, the predictor sees only the clip that ends at $t$. Priors and probes, including the current-step probe, are fitted on the fitting procedures of each design only, no choice is made on test procedures, and clip, stride, pooling, probe configuration and precision are identical across arms. All features are extracted on a single NVIDIA L4 (24\,GB) with a multi-worker data loader from frames that are decimated to the clip time points before extraction. For \vjepa{}, one encoder pass and two predictor calls per clip write \Aa{}, \Ab{} and \Ac{} at 2.9 clips/s, about 5.7 GPU-hours for the 58{,}262 clips. \At{} runs at 4.7 clips/s. We will release labels, folds, extraction and probe code.

\section{Results}
\label{sec:results}

\begin{table*}[t]
\centering
\footnotesize
\setlength{\tabcolsep}{4pt}
\begin{tabular}{@{}l cccc cccc@{}}
\toprule
 & \multicolumn{4}{c}{fold~1\,$\leftrightarrow$\,fold~2, 8 procedures} & \multicolumn{4}{c}{Official split, 5 procedures} \\
\cmidrule(lr){2-5}\cmidrule(l){6-9}
Method & 30\,s & 2\,min & 5\,min & 10\,min & 30\,s & 2\,min & 5\,min & 10\,min \\
\midrule
\multicolumn{9}{@{}l}{\emph{Label-only priors, ground-truth current step}} \\
Persistence                          & \textbf{60.5} & \textbf{38.9} & 18.8 & 8.6  & \textbf{61.3} & \textbf{38.3} & 21.0 & 8.7 \\
Naive2                               & 57.1 & 34.9 & 17.4 & 11.6 & 61.3 & 34.2 & 19.7 & 18.8 \\
Workflow (step, elapsed time)        & 58.5 & 35.3 & \textbf{23.2} & 13.4 & 59.8 & 33.8 & \textbf{23.7} & 20.3 \\
Workflow (full table)                & 55.1 & 31.3 & 21.3 & \textbf{15.3} & 59.0 & 33.2 & 23.2 & \textbf{23.4} \\
\midrule
\multicolumn{9}{@{}l}{\emph{Label-only priors, current step recognized from \At{} features}} \\
Persistence                          & 33.3 & 24.6 & 15.5 & 8.0  & 34.6 & 25.7 & 15.7 & 6.6 \\
Workflow (step, elapsed time)        & 31.1 & 21.8 & 13.5 & 11.3 & 31.4 & 24.5 & 14.9 & 14.2 \\
\midrule
\multicolumn{9}{@{}l}{\emph{Video arms (frozen backbone, attentive probe)}} \\
\Aa{} \vjepa{} encoder               & 33.5 & 24.8 & 22.6 & 18.4 & 38.4 & 29.5 & 27.9 & 24.1 \\
\Ab{} + predictor, future            & 33.5 & 25.8 & 22.9 & 17.7 & 37.2 & 26.7 & 26.3 & 21.2 \\
\Ac{} + predictor, observed          & 33.4 & 25.8 & 22.8 & 18.3 & 36.4 & 28.5 & 26.4 & 22.1 \\
\At{} InternVideo2-1B                & 34.2 & 26.6 & 22.3 & 18.7 & 37.3 & 29.3 & 24.6 & 22.7 \\
\midrule
\multicolumn{9}{@{}l}{\emph{Same probe with the step-and-time token (true current step and its timing, post hoc, exploratory)}} \\
Step-and-time token only             & 51.9 & 30.0 & 19.0 & 14.5 & - & - & - & - \\
\Aa{} tokens + step-and-time token   & 52.7 & 33.9 & 26.2 & 21.4 & - & - & - & - \\
\At{} tokens + step-and-time token   & 53.6 & 34.7 & 25.9 & 19.4 & - & - & - & - \\
\midrule
$\dba$, verdict            & $+0.0$\,B & $+0.9$\,I & $+0.2$\,B & $-0.7$\,I & $-1.2$ & $-2.8$ & $-1.6$ & $-3.0$ \\
\quad interval             & {\scriptsize$[-1.1, 1.1]$} & {\scriptsize$[-0.8, 2.8]$} & {\scriptsize$[-1.4, 1.8]$} & {\scriptsize$[-2.8, 1.2]$} & & & & \\
$\dbc$, verdict            & $+0.1$\,B & $0.0$\,B & $+0.1$\,B & $-0.5$\,B & $+0.8$ & $-1.8$ & $-0.1$ & $-0.9$ \\
\quad interval             & {\scriptsize$[-1.0, 1.4]$} & {\scriptsize$[-1.5, 1.4]$} & {\scriptsize$[-1.6, 1.9]$} & {\scriptsize$[-1.8, 0.7]$} & & & & \\
\bottomrule
\end{tabular}
\caption{Macro-F1 (\%) for the step at $t+h$, surgical stratum, mean over procedures, seed~1. Bold: the bar, i.e.\ the label-only prior selected on fold~1\,$\leftrightarrow$\,fold~2 for each horizon (Section~\ref{sec:baselines}). Fold~1\,$\leftrightarrow$\,fold~2 is the verdict design, the official split is descriptive. Differences are in macro-F1 points, with the verdict of Section~\ref{sec:protocol} (B: equivalent within $\pm 2$, I: inconclusive) and, below them, the exact sign-flip interval. The primary comparison is $\dba$ at 2\,min on fold~1\,$\leftrightarrow$\,fold~2. Official-split differences are means only: with 5 procedures no verdict is possible. The post-hoc rows were run on fold~1\,$\leftrightarrow$\,fold~2 only. Top-1 accuracy, all anchors, linear readouts, the binary task, V-JEPA~2, probe seeds and per-procedure values are in Appendix~\ref{sec:appendix}.}
\label{tab:main}
\end{table*}

\subsection{Workflow structure and entropy}
The current step removes most of the uncertainty about the step at short horizons (Table~\ref{tab:entropy}). On the common anchor set, the entropy of the future step falls from 3.5 to 0.7\,bits at 30\,s and to 1.4\,bits at 2\,min once the current step is known. The time elapsed in the step removes a further 0.1 to 0.2\,bits. At 10\,min, 2.1 of 3.7\,bits remain. 

\begin{table}[t]
\centering
\small
\setlength{\tabcolsep}{4pt}
\begin{tabular}{@{}lcccc@{}}
\toprule
Entropy (bits) & 30\,s & 2\,min & 5\,min & 10\,min \\
\midrule
$H(S_{t+h})$                        & 3.45 & 3.51 & 3.63 & 3.74 \\
$H(S_{t+h}\mid S_t)$                & 0.73 & 1.36 & 1.90 & 2.26 \\
$H(S_{t+h}\mid S_t, b(\tau_t))$     & 0.64 & 1.18 & 1.70 & 2.07 \\
\bottomrule
\end{tabular}
\caption{Entropy of the future step, surgical stratum, common anchor set, all 13 procedures, descriptive plug-in estimates, not bounds on any model.}
\label{tab:entropy}
\end{table}

\begin{figure*}[t]
\centering
\includegraphics[width=0.45\textwidth]{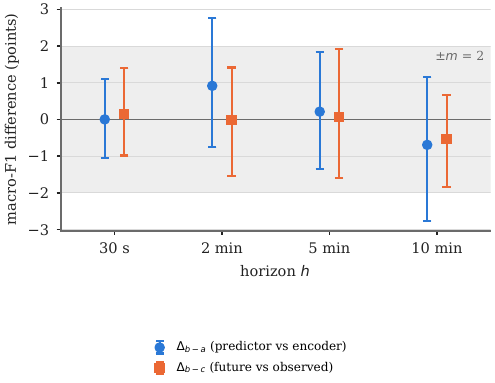}\hfill
\includegraphics[width=0.45\textwidth]{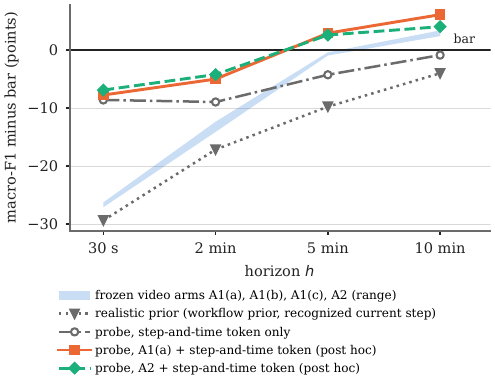}
\caption{Fold~1\,$\leftrightarrow$\,fold~2, surgical stratum. (a)~$\dba$ and $\dbc$ per horizon with the exact sign-flip interval, shaded band: margin $\pm m = 2$ points. (b)~Macro-F1 minus the bar (zero line): range of the four frozen video arms, realistic prior, and the probe with the step-and-time token alone or with \Aa{} or \At{} tokens (post hoc, exploratory).}
\label{fig:results}
\end{figure*}

\subsection{Does the predictor add signal?}
No detectable gain beyond the encoder (Table~\ref{tab:main}, Figure~\ref{fig:results}a). For the primary comparison, $\dba$ at 2\,min on fold~1\,$\leftrightarrow$\,fold~2 is $+0.9$ macro-F1 points with interval $[-0.8, 2.8]$ ($p = 0.21$), which is inconclusive: the interval excludes gains above 2.8 points but crosses the margin. At 30\,s and 5\,min the interval lies inside $\pm 2$ points (equivalent), and at 10\,min the comparison is inconclusive ($-0.7$, $[-2.8, 1.2]$). $\dbc$ is equivalent to zero at every horizon, so predicted \emph{future} tokens do no better than the same number of predictor tokens for positions the encoder has already seen. On the official split, $\dba$ is negative at every horizon ($-1.2$ to $-3.0$, descriptive).

\subsection{Do video arms beat the workflow prior?}
Not when the prior knows the current step. At 30\,s and 2\,min, the bar is 26 to 27 and 12 to 14 points above every video arm, and \Aa{} and \Ab{} are below the bar on all 8 procedures (verdict D, exploratory $p = 0.008$ at 2\,min, the smallest attainable with 8 procedures, and Holm-adjusted $p = 0.023$ at 30\,s). The primary comparison for \At{} gives the same verdict: $-12.3$ points at 2\,min, interval $[-18.2, -7.0]$, below the bar on all 8 procedures (D), at 5 and 10\,min it is inconclusive ($-0.9$ and $+3.4$). For the \vjepa{} arms, the differences are within 1 point of the bar at 5\,min (22.6 to 22.9 against 23.2) and nominally above it at 10\,min ($+2.4$ and $+3.1$ points for \Ab{} and \Aa{}), with intervals that reach past the margin. No video arm is shown to beat the bar at any horizon, which is outcome~C. The four video arms, including InternVideo2, stay within 2 points of each other at every horizon (Figure~\ref{fig:results}b). The picture changes when the current step must be recognized by a probe on \At{} features, which is correct for about half of the anchors (50.7\% top-1). The best prior fed with this recognized step (persistence up to 5\,min, the workflow prior at 10\,min) reaches 33.3, 24.6, 15.5 and 11.3 macro-F1. The video arms match it at 30\,s and 2\,min (0.1 to 2.0 points above) and lead it by 6.4 to 7.4 points at 5 and 10\,min (descriptive). Persistence loses 27.2 points at 30\,s when the recognized step replaces the true one, so most of the bar's advantage comes from knowing the current step exactly.

\subsection{Does video add beyond the current step? (post hoc)}
Given the step-and-time token (the ground-truth current step and its timing), the probe without video reaches 51.9, 30.0, 19.0 and 14.5 macro-F1. The trained probe does not recover persistence from the true step ($-8.6$ and $-8.9$ points at 30\,s and 2\,min), so part of every arm’s gap to the bar reflects the probe recipe, not the features. Comparisons between arms use the same probe architecture and training recipe, but their outcomes may still depend on the readout. Adding \vjepa{} tokens to the same probe raises macro-F1 by 0.8, 3.9, 7.2 and 7.0 points. The gain has verdict A at 5 and 10\,min ($p = 0.008$, Holm-adjusted $0.023$) and inconclusive at 30\,s and 2\,min ($p = 0.53$ and $0.06$). InternVideo2 tokens give a similar gain ($+1.7$, $+4.7$, $+6.9$ and $+4.9$ points, verdict A at 2 and 5\,min). With the current step known, both video probes are above the bar at 5 and 10\,min with verdict A (\vjepa{}: $+2.9$ and $+6.1$ points) but remain below it at 30\,s and 2\,min.

\subsection{Binary task}
For ``the step changes within $h$'', scored from the change head of the probes trained on all anchors, the hazard prior (label-only, ground-truth current step and elapsed time) reaches a higher AUPRC than every video arm on fold~1\,$\leftrightarrow$\,fold~2: 73.2 against 59.4 to 61.9 at 30\,s, and 90.0 against 84.7 to 86.2 at 2\,min. \Ab{} and \Aa{} do not differ, and the official split shows the same pattern. At 5 and 10\,min 94 to 100\% of anchors are positive, so AUPRC there is not interpreted (Table~\ref{tab:app-binary}).

\section{Discussion}
\label{sec:discussion}

The result combines outcomes B and C. The frozen predictor's future tokens add no detectable gain: \Ab{} is equivalent to \Aa{} at 30\,s and 5\,min, inconclusive at 2 and 10\,min, and equivalent to the token-matched control \Ac{} at every horizon, as \citet{wei2026humanjepa} found on human video. Because tokens are pooled and the probe has no positional or type embedding, this null result holds for our readout; we cannot separate a predictor without future information from a readout that cannot use it. On a scripted procedure such as RARP, knowing the current step exactly is worth more 30\,s or 2\,min ahead than any frozen video representation we tested. Given that step, however, video adds about 7 points at 5 and 10\,min (post hoc), which suggests that the features carry information about the step minutes ahead and that weak step recognition (about half of the anchors correct) is a limit. The remaining room for video models lies in step recognition and minute horizons, not in the seconds-ahead output of a frozen predictor.

GraSP has 13 procedures of one type, from one hospital and three surgeons, with five test procedures. Verdicts rest on 8 dependent procedures (fold~1\,$\leftrightarrow$\,fold~2) and one seed. Our intervals are correspondingly wide, and we make no claim about generalization to other procedures or centers. We study frozen features only. Pooling to $4\times4$ tokens per time bin departs from the official probe, which reads full token grids; we apply it to all arms but did not measure its cost. Probe settings were fixed without learning-rate selection and the probes reach near-zero training loss, so tuned settings could score differently. The surgical stratum keeps anchors whose current and target steps are both non-Idle, so it conditions on future labels. Arms and priors are scored on the same rows, and the results apply to that subset. The official test labels were used earlier (Aug.--Sep.\ 2026) for label-only baselines, not for any model or setting choice, so the official split is not an untouched holdout and is reported descriptively.

Natural next steps are a surgically adapted encoder pretrained without the evaluated procedures (OmniRAS includes GraSP \citep{borgioli2026omniras}), a predictor trained to reach minute horizons, and further datasets.

\section{Conclusion}
\label{sec:conclusion}
On GraSP, adding the frozen \vjepa{} predictor's future tokens to the encoder changes macro-F1 by less than one point at every horizon on fold~1\,$\leftrightarrow$\,fold~2, the same as adding predictor tokens for already-observed positions. No frozen video arm, including InternVideo2, beats a label-only prior that knows the current step: the prior leads by at least 26 points at 30\,s and 12 points at 2\,min, and from 5\,min the comparison is inconclusive. Given the ground-truth current step and its timing, however, video features add about 7 points at 5 and 10\,min and beat the prior (post hoc), suggesting that the features carry information and that step recognition may be a limit. Anticipation results on structured procedures should be reported against a time-aware workflow prior and, for predictor features, a token-matched control.


\section*{Acknowledgments}
This paper was accepted for presentation at the First Workshop
on Medical World Models (MedWM), held in conjunction with AAAI-27.
\bibliography{references}

\appendix

\section{Additional results}
\label{sec:appendix}
All tables use the surgical stratum unless stated, seed~1, and the mean over procedures. Folds means fold~1\,$\leftrightarrow$\,fold~2. The bar is the label-only prior selected on the folds for each horizon (Section~\ref{sec:baselines}).

\noindent\begin{minipage}{\columnwidth}\centering
\centering
\footnotesize
\setlength{\tabcolsep}{4pt}
\resizebox{\columnwidth}{!}{%
\begin{tabular}{@{}l cccc cccc@{}}
\toprule
 & \multicolumn{4}{c}{fold~1\,$\leftrightarrow$\,fold~2} & \multicolumn{4}{c}{Official split} \\
\cmidrule(lr){2-5}\cmidrule(l){6-9}
Method & 30\,s & 2\,min & 5\,min & 10\,min & 30\,s & 2\,min & 5\,min & 10\,min \\
\midrule
Bar (true current step) & 78.8 & 58.8 & 38.2 & 22.2 & 76.6 & 56.6 & 40.3 & 36.1 \\
Workflow prior, recognized step & 41.6 & 34.3 & 23.0 & 19.1 & 42.7 & 37.9 & 26.9 & 30.0 \\
\Aa{} \vjepa{} encoder & 44.3 & 35.4 & 32.0 & 25.4 & 50.1 & 43.5 & 37.2 & 31.7 \\
\Ab{} + predictor, future & 43.9 & 36.6 & 31.5 & 25.7 & 48.2 & 38.6 & 36.8 & 28.7 \\
\Ac{} + predictor, observed & 44.2 & 36.6 & 31.5 & 25.6 & 48.4 & 41.1 & 37.6 & 30.8 \\
\At{} InternVideo2-1B & 46.2 & 37.0 & 30.8 & 26.5 & 48.0 & 42.6 & 35.4 & 31.1 \\
\bottomrule
\end{tabular}}
\captionof{table}{Top-1 accuracy (\%), surgical stratum.}
\label{tab:app-acc}
\end{minipage}
\medskip

\noindent\begin{minipage}{\columnwidth}\centering
\centering
\footnotesize
\setlength{\tabcolsep}{4pt}
\begin{tabular}{@{}lcccc@{}}
\toprule
Method & 30\,s & 2\,min & 5\,min & 10\,min \\
\midrule
Bar (true current step) & 48.8 & 28.9 & 15.0 & 9.6 \\
\Aa{} \vjepa{} encoder & 24.9 & 18.2 & 15.2 & 14.2 \\
\Ab{} + predictor, future & 26.2 & 18.0 & 15.6 & 14.1 \\
\Ac{} + predictor, observed & 26.9 & 17.7 & 15.3 & 14.4 \\
\At{} InternVideo2-1B & 26.8 & 18.9 & 16.3 & 13.9 \\
\bottomrule
\end{tabular}
\captionof{table}{Macro-F1 (\%), all anchors with a target (Idle included), fold~1\,$\leftrightarrow$\,fold~2.}
\label{tab:app-all}
\end{minipage}
\medskip

\noindent\begin{minipage}{\columnwidth}\centering
\centering
\footnotesize
\setlength{\tabcolsep}{4pt}
\begin{tabular}{@{}lcccc@{}}
\toprule
Method & 30\,s & 2\,min & 5\,min & 10\,min \\
\midrule
\Aa{} linear & 33.8 & 25.6 & 21.9 & 17.5 \\
\Ab{} linear & 33.6 & 25.7 & 21.5 & 17.5 \\
\Ac{} linear & 33.8 & 25.6 & 21.5 & 17.5 \\
\At{} linear (768-d) & 32.5 & 24.0 & 19.6 & 15.7 \\
V-JEPA~2 \Aa{} attentive & 32.1 & 24.5 & 21.4 & 18.5 \\
V-JEPA~2 \Ab{} attentive & 33.1 & 25.1 & 21.5 & 18.2 \\
V-JEPA~2 \Ac{} attentive & 32.9 & 25.1 & 21.3 & 17.7 \\
\bottomrule
\end{tabular}
\captionof{table}{Macro-F1 (\%), fold~1\,$\leftrightarrow$\,fold~2, surgical: linear readouts on the pooled vector, and V-JEPA~2 ViT-L at 256\,px through the same pipeline and probe.}
\label{tab:app-linear}
\end{minipage}
\medskip

\noindent\begin{minipage}{\columnwidth}\centering
\centering
\footnotesize
\setlength{\tabcolsep}{4pt}
\begin{tabular}{@{}llcccc@{}}
\toprule
Design & Method & 30\,s & 2\,min & 5\,min & 10\,min \\
\midrule
Folds & Hazard prior & 73.2 & 90.0 & 97.4 & 100.0 \\
 & \Aa{} & 61.9 & 85.1 & 97.1 & 100.0 \\
 & \Ab{} & 61.5 & 86.2 & 96.9 & 100.0 \\
 & \Ac{} & 59.7 & 84.7 & 97.2 & 100.0 \\
 & \At{} & 59.4 & 84.7 & 96.3 & 100.0 \\
 & Positive share & 42.1 & 77.4 & 96.6 & 100.0 \\
\midrule
Official & Hazard prior & 75.0 & 92.7 & 95.8 & 98.5 \\
 & \Aa{} & 61.4 & 86.6 & 94.5 & 98.2 \\
 & \Ab{} & 60.8 & 86.0 & 95.0 & 98.2 \\
 & Positive share & 44.4 & 79.1 & 93.6 & 98.5 \\
\bottomrule
\end{tabular}
\captionof{table}{Step changes within $h$: AUPRC (\%) from the change head of the probes trained on all anchors, and the hazard prior (ground-truth current step and elapsed time); anchors whose current step is not Idle. The positive share is the no-skill reference; at 5 and 10\,min it approaches 100\% and AUPRC carries little information.}
\label{tab:app-binary}
\end{minipage}
\medskip

\noindent\begin{minipage}{\columnwidth}\centering
\centering
\footnotesize
\setlength{\tabcolsep}{4pt}
\begin{tabular}{@{}llcccc@{}}
\toprule
Design & Method & 30\,s & 2\,min & 5\,min & 10\,min \\
\midrule
Folds & \Aa{} seed 1 & 33.5 & 24.8 & 22.6 & 18.4 \\
 & \Ab{} seed 1 & 33.5 & 25.8 & 22.9 & 17.7 \\
 & \Aa{} seed 2 & 33.8 & 25.2 & 22.0 & 17.7 \\
 & \Ab{} seed 2 & 34.5 & 24.4 & 22.5 & 17.9 \\
 & \Aa{} seed 3 & 35.1 & 25.5 & 22.0 & 18.9 \\
 & \Ab{} seed 3 & 33.6 & 25.2 & 22.3 & 18.5 \\
 & $\dba$ seed 1 & $+0.0$ & $+0.9$ & $+0.2$ & $-0.7$ \\
 & $\dba$ seed 2 & $+0.6$ & $-0.7$ & $+0.4$ & $+0.2$ \\
 & $\dba$ seed 3 & $-1.5$ & $-0.3$ & $+0.2$ & $-0.4$ \\
\midrule
Official & \Aa{} seed 1 & 38.4 & 29.5 & 27.9 & 24.1 \\
 & \Ab{} seed 1 & 37.2 & 26.7 & 26.3 & 21.2 \\
 & \Aa{} seed 2 & 36.8 & 28.7 & 27.0 & 23.2 \\
 & \Ab{} seed 2 & 36.9 & 29.1 & 25.2 & 20.7 \\
 & \Aa{} seed 3 & 38.2 & 29.0 & 25.6 & 21.5 \\
 & \Ab{} seed 3 & 35.8 & 28.3 & 26.2 & 21.5 \\
 & $\dba$ seed 1 & $-1.2$ & $-2.8$ & $-1.6$ & $-3.0$ \\
 & $\dba$ seed 2 & $+0.1$ & $+0.4$ & $-1.8$ & $-2.5$ \\
 & $\dba$ seed 3 & $-2.4$ & $-0.7$ & $+0.6$ & $+0.0$ \\
\bottomrule
\end{tabular}
\captionof{table}{Macro-F1 (\%) of \Aa{} and \Ab{} with probe seeds 1 to 3, surgical stratum; the last three rows of each design give $\dba$ per seed.}
\label{tab:app-seeds}
\end{minipage}
\medskip

\noindent\begin{minipage}{\columnwidth}\centering
\centering
\footnotesize
\setlength{\tabcolsep}{2.6pt}
\begin{tabular}{@{}lcccccccc@{}}
\toprule
Method & 001 & 002 & 003 & 004 & 007 & 014 & 015 & 021 \\
\midrule
Bar & 38.9 & 34.6 & 41.3 & 42.5 & 34.0 & 37.2 & 38.6 & 44.3 \\
\Aa{} & 21.4 & 21.9 & 18.7 & 31.7 & 25.3 & 22.0 & 30.9 & 26.7 \\
\Ab{} & 24.9 & 23.7 & 21.6 & 30.9 & 27.3 & 20.8 & 30.3 & 26.3 \\
\Ac{} & 24.5 & 22.2 & 20.4 & 31.8 & 29.0 & 22.9 & 31.2 & 24.0 \\
\At{} & 20.5 & 23.1 & 21.8 & 35.8 & 29.6 & 24.2 & 31.3 & 26.2 \\
\bottomrule
\end{tabular}
\captionof{table}{Macro-F1 (\%) per procedure at $h = 2$\,min, fold~1\,$\leftrightarrow$\,fold~2, surgical stratum (procedures by CASE number; each is scored by the model fitted on the other fold).}
\label{tab:app-proc}
\end{minipage}
\medskip

\end{document}